\documentclass[11pt]{article}

\usepackage[preprint]{acl}

\usepackage{times}
\usepackage{latexsym}
\usepackage[T1]{fontenc}
\usepackage[utf8]{inputenc}
\usepackage{microtype}

\usepackage{amsmath,amsfonts,amssymb}
\usepackage{algorithmic}
\usepackage{algorithm}
\usepackage{array}
\usepackage{url}
\usepackage{graphicx}
\usepackage{booktabs}
\usepackage{tikz}
\usetikzlibrary{shapes.geometric, arrows.meta, positioning, shadows}
\title{E-LongRAG: Adaptive Post-Retrieval Filtering for Efficient Long-Context Retrieval-Augmented Generation}

\author{Pranav Vinodh \\
  Department of Information Technology \\
  National Institute of Technology Karnataka (NITK), Surathkal, India \\
  \texttt{pranav.vinodh@nitk.edu.in} \\}

\begin{document}
\maketitle

\begin{abstract}
Retrieval-Augmented Generation (RAG) faces a trade-off between preserving multi-document context and controlling inference cost. Short-passage retrieval ($100$--$300$ tokens) fragments multi-hop evidence, while LongRAG ($\approx 4,000$-token chunks) improves recall at the cost of long prompts, high pre-fill latency, and distractor noise.

We present E-LongRAG, a post-retrieval filtering pipeline that separates coarse retrieval from prompt construction. It combines multi-passage pooled dense indexing with Okapi BM25 via Reciprocal Rank Fusion (RRF), splits retrieved chunks into paragraphs scored by a 22M-parameter MiniLM cross-encoder, and filters them using a query-adaptive threshold $\tau(q) = \max(\tau_{\min}, \mu_s - \alpha\sigma_s)$ with cosine deduplication.

On 200 HotpotQA validation queries with \texttt{Qwen2.5-1.5B-Instruct}, E-LongRAG cuts prompt length by 70\%, lowers end-to-end GPU latency by $1.8\times$, preserves Exact Match (46.0\%), and raises Answer Token F1 from 25.0\% to 34.0\%. In 8,000-token haystack tests across five depths, it keeps accuracy constant across all positions while running $2.95\times$ faster. An optional 50\% cascade pre-pruning step further cuts prompt length by 81\% and reduces cross-encoder latency by 30\%.
\end{abstract}

\section{Introduction}
Retrieval-Augmented Generation (RAG) grounds Large Language Models (LLMs) in external corpora without updating model weights~\cite{rag_lewis}. Standard RAG systems index short passages of $100$--$300$ tokens~\cite{dpr, sbert}. While compact, short passages often miss at least one required hop on multi-hop questions~\cite{hotpotqa, longrag}.

To preserve document context, \citet{longrag} introduced LongRAG, grouping contiguous text into $2,000$--$4,000$-token chunks. Passing uncompressed long chunks directly to the reader LLM creates three bottlenecks: (1) quadratic self-attention pre-fill latency and linear KV-cache growth~\cite{flashattention}; (2) position sensitivity across long prompts~\cite{lostinthemiddle}; and (3) distractor noise that inflates API cost and causes the reader to copy irrelevant spans.

We introduce E-LongRAG, a lightweight filtering pipeline that keeps coarse retrieval for coverage while pruning irrelevant paragraphs before generation. Our contributions are:
\begin{itemize}
    \item \textbf{Pooled hybrid indexing:} Max-mean paragraph pooling paired with Okapi BM25 via RRF ($c=60$) to avoid bi-encoder truncation and lexical misses.
    \item \textbf{Adaptive filtering and cascade pre-pruning:} A score-distribution cutoff $\tau(q)$ with cosine deduplication, plus an optional 50\% RRF pre-filter before cross-encoding.
    \item \textbf{End-to-end evaluation:} Real HotpotQA benchmarks, 8k-token positional stress tests, component ablations, a 42-point hyperparameter sweep, and API/KV-cache cost analysis.
\end{itemize}

\section{Related Work}
Bi-encoders such as DPR~\cite{dpr} and Sentence-BERT~\cite{sbert} enable fast inner-product retrieval but truncate inputs past 256--512 tokens, dropping trailing text in 4k chunks. LongRAG~\cite{longrag} improves multi-hop recall on HotpotQA~\cite{hotpotqa} and 2WikiMultiHopQA~\cite{twowikimultihop} via long retrieval units, yet long prompts incur high pre-fill compute and position-dependent accuracy drops~\cite{lostinthemiddle}. Cross-encoders~\cite{crossencoder} model full query-passage token interaction but cannot ingest 4k tokens whole. E-LongRAG combines hybrid BM25~\cite{bm25} and dense RRF~\cite{rrf} retrieval over pooled chunks with paragraph-level cross-encoder filtering.

\section{The E-LongRAG Pipeline}
\label{sec:architecture}
\begin{figure}[!t]
\centering
\begin{tikzpicture}[
    node distance=0.45cm and 0.3cm,
    box/.style={draw, rounded corners=2pt, font=\scriptsize\bfseries, align=center, minimum height=0.52cm},
    qbox/.style={box, fill=blue!10, draw=blue!70, text width=2.2cm},
    idxbox/.style={box, fill=purple!10, draw=purple!70, text width=2.5cm},
    procbox/.style={box, fill=teal!10, draw=teal!70, text width=2.5cm},
    filterbox/.style={box, fill=orange!20, draw=orange!80!black, text width=2.5cm},
    outbox/.style={box, fill=green!15, draw=green!70!black, text width=2.2cm},
    arr/.style={-{Stealth[scale=0.8]}, thick, draw=gray!80}
]
    \node (q) [qbox] {Query $q$};
    \node (hybrid) [idxbox, right=of q] {Hybrid RRF\\(Pooled Dense + BM25)};
    \node (slice) [procbox, below=of hybrid] {Paragraph Slicing\\(+ Opt. 50\% Pre-Prune)};
    \node (rerank) [procbox, left=of slice] {MiniLM Cross-Encoder};
    \node (filter) [filterbox, below=of rerank] {Cutoff $\tau(q)$ + Dedup $\delta$};
    \node (reader) [outbox, right=of filter] {Reader LLM};

    \draw [arr] (q) -- (hybrid);
    \draw [arr] (hybrid) -- (slice);
    \draw [arr] (slice) -- (rerank);
    \draw [arr] (rerank) -- (filter);
    \draw [arr] (filter) -- (reader);
\end{tikzpicture}
\caption{The four-stage E-LongRAG pipeline.}
\label{fig:architecture}
\end{figure}
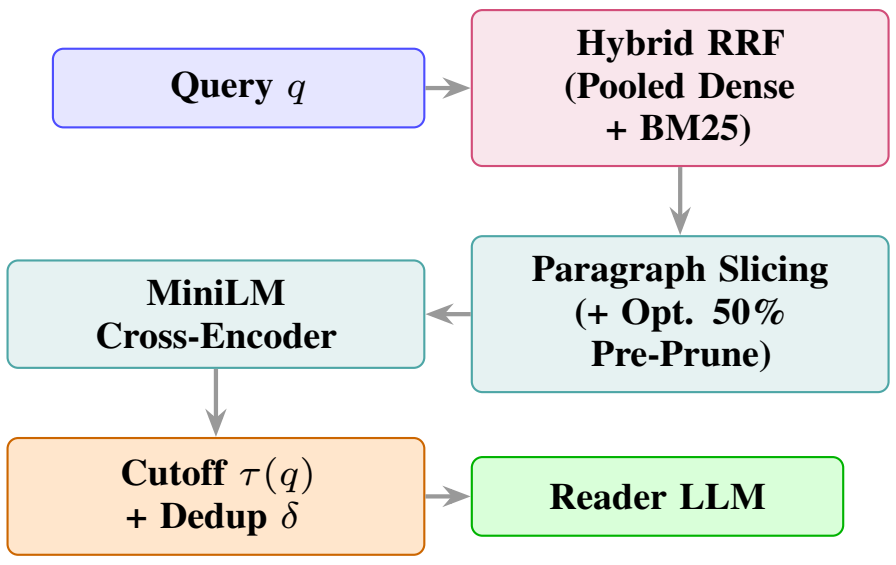

In multi-hop RAG, retrieving $k$ short passages independently causes joint recall $\prod_{j=1}^k P(p_{e_j} \in \mathcal{R}_K \mid q)$ to decay with $k$, whereas long chunks inflate pre-fill compute ($\text{FLOPs}_{\text{prefill}} = 4Nd^2 + 2N^2d$) and dilute attention over distractors. E-LongRAG resolves this in four stages (Fig.~\ref{fig:architecture}, Algorithm~\ref{alg:elongrag}).

\subsection{Pooled Long-Chunk Indexing \& Hybrid RRF}
Each long chunk $C_j$ is split into paragraphs $\mathcal{P}_j = \{p_{j,1}, \dots, p_{j,m}\}$. Each normalized paragraph vector $\mathbf{v}_{j,k} = E(p_{j,k}) / \|E(p_{j,k})\|_2$ is aggregated via max-mean pooling:
\begin{equation}
\mathbf{v}_{C_j}^{\text{raw}} = \max_{k}(\mathbf{v}_{j,k}) + 0.5 \cdot \frac{1}{m}\sum_{k=1}^m \mathbf{v}_{j,k}
\end{equation}
and L2-normalized for FAISS inner-product search. To preserve exact entity matches alongside semantic paraphrases, we fuse dense rankings with Okapi BM25 ($k_1=1.5, b=0.75$)~\cite{bm25} via RRF~\cite{rrf} ($c=60$):
\begin{equation}
\text{RRF}(C) = \frac{1}{c + r_{\text{dense}}(C)} + \frac{1}{c + r_{\text{BM25}}(C)}
\end{equation}

\subsection{Paragraph Reranking, Cascade \& Adaptive Filtering}
Retrieved chunks are split into paragraphs $\mathcal{S} = \{s_1, \dots, s_P\}$ ($150$--$300$ tokens) and scored with \texttt{\small ms-marco-MiniLM-L-6-v2} (22.7M parameters), avoiding extra LLM query-expansion calls (e.g., HyDE) to keep latency and cost low. In our \textbf{Cascade Pre-Pruning} variant, we rank paragraphs by Stage-1 RRF and drop the bottom 50\% (keeping at least 3 paragraphs) before cross-encoding, halving reranker inputs using embeddings already computed for deduplication.

Given cross-encoder score mean $\mu_s$ and standard deviation $\sigma_s$, we retain paragraphs above a query-adaptive cutoff:
\begin{equation}
\tau(q) = \max(\tau_{\min}, \mu_s - \alpha \cdot \sigma_s)
\end{equation}
with default $\tau_{\min}=0.40, \alpha=0.50$ (fallback: top-1). Surviving paragraphs are sorted descending and greedily deduplicated, discarding any passage with cosine similarity $\ge \delta$ ($\delta=0.85$) to a higher-ranked retained passage.

\begin{figure*}[!t]
\centering
\includegraphics[width=0.92\textwidth]{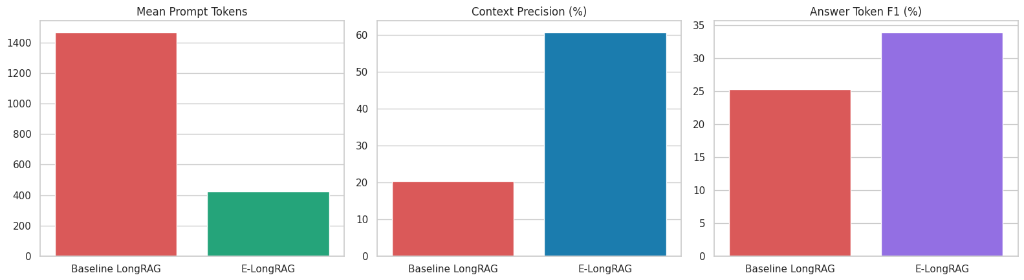}
\caption{Mean prompt tokens, context precision, and answer Token F1 on HotpotQA ($N=200$, \texttt{Qwen2.5-1.5B-Instruct}).}
\label{fig:hotpotqa_main}
\end{figure*}

\begin{algorithm}[!t]
\caption{E-LongRAG Post-Retrieval Filtering}
\label{alg:elongrag}
\begin{algorithmic}[1]
\REQUIRE Query $q$, Chunks $\mathcal{C}$, $\alpha=0.50$, $\delta=0.85$, $\tau_{\min}=0.40$
\STATE Retrieve top-$K$ chunks via RRF(FAISS, BM25); slice into paragraphs $\mathcal{S}$
\STATE \textit{(Optional Cascade)} Keep top 50\% of $\mathcal{S}$ by RRF rank
\STATE Score $s_i \in \mathcal{S}$ with MiniLM cross-encoder; compute $\mu_s, \sigma_s$
\STATE $\tau(q) \leftarrow \max(\tau_{\min}, \mu_s - \alpha \cdot \sigma_s)$
\STATE $\mathcal{S}_{\text{cand}} \leftarrow [s \in \mathcal{S} \mid s.\text{score} \ge \tau(q)]$ sorted descending (fallback: top-1)
\STATE $\mathcal{S}_{\text{kept}} \leftarrow []$
\FORALL{$s \in \mathcal{S}_{\text{cand}}$}
    \IF{$\forall r \in \mathcal{S}_{\text{kept}}, \ \text{CosineSim}(E(s), E(r)) < \delta$}
        \STATE $\mathcal{S}_{\text{kept}}.\text{append}(s)$
    \ENDIF
\ENDFOR
\RETURN $\mathcal{S}_{\text{kept}}$
\end{algorithmic}
\end{algorithm}

\section{Experimental Setup}
We evaluate on the public \textbf{HotpotQA} distractor validation split (\texttt{hotpotqa/hotpot\_qa})~\cite{hotpotqa} and \textbf{WikiText-2} distractors (\texttt{Salesforce/wikitext}) with \texttt{Qwen/Qwen2.5-1.5B-Instruct} (FP16, greedy decoding):
\begin{itemize}
    \item \textbf{Main Benchmark ($N=200$):} Baseline LongRAG (all 10 documents) vs. E-LongRAG on prompt tokens, Exact Match (EM), Token F1, supporting-fact precision/recall, and end-to-end GPU latency.
    \item \textbf{Positional Stress Test ($N=30$, 5 depths):} Gold evidence placed at $0\%, 25\%, 50\%, 75\%, 100\%$ depth inside $\approx 8,000$-token WikiText-2 haystacks.
    \item \textbf{Ablation \& Sweep ($N=150$):} 6-way component ablation (including 50\% cascade pre-pruning) and a 42-point grid sweep over $\alpha \in [0.0, 1.5]$ and $\delta \in [0.70, 0.95]$.
\end{itemize}

\section{Results and Discussion}

\subsection{Main HotpotQA Results}
Table~\ref{tab:main_results} and Fig.~\ref{fig:hotpotqa_main} summarize the 200-query benchmark. E-LongRAG cuts prompt length by 70.3\% and nearly triples context precision. Exact Match stays at 46.0\%, while Answer Token F1 increases by 9.0 points because pruning distractors reduces noisy span copying. Including $48.3\text{ ms}$ of filtering time, end-to-end GPU latency drops by 45.4\% ($1.83\times$ faster).

\begin{table}[!ht]
\centering
\caption{HotpotQA results ($N=200$, \texttt{Qwen2.5-1.5B-Instruct}). End-to-end latency includes $48.3\text{ ms}$ filtering overhead.}
\label{tab:main_results}
\resizebox{\columnwidth}{!}{%
\begin{tabular}{lcc}
\toprule
\textbf{Metric} & \textbf{Baseline LongRAG} & \textbf{E-LongRAG} \\
\midrule
Mean Prompt Tokens & $1,468.4$ & \textbf{$421.5$} \\
Exact Match (\%) & $46.0$ & \textbf{$46.0$} \\
Answer Token F1 (\%) & $25.0$ & \textbf{$34.0$} \\
Context Precision (\%) & $20.4$ & \textbf{$60.7$} \\
Supporting-Fact Recall (\%) & \textbf{$100.0$} & $72.5$ \\
Reader Latency (ms) & $825.4$ & \textbf{$402.6$} \\
End-to-End Latency (ms) & $825.4$ & \textbf{$451.0$} \\
\bottomrule
\end{tabular}%
}
\end{table}

\subsection{Positional Robustness \& Hyperparameter Sweep}
\begin{figure*}[!t]
\centering
\begin{minipage}[t]{0.49\textwidth}
    \centering
    \includegraphics[width=\linewidth]{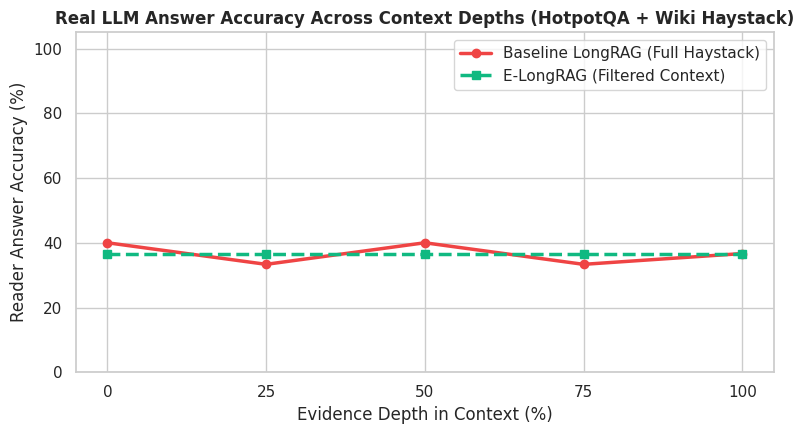}
\end{minipage}\hfill
\begin{minipage}[t]{0.49\textwidth}
    \centering
    \includegraphics[width=\linewidth]{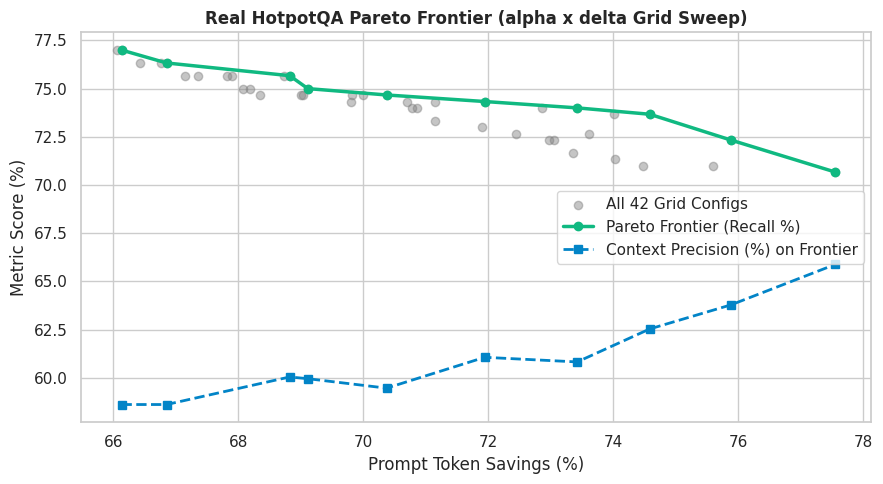}
\end{minipage}
\caption{\textbf{Left:} Reader accuracy across five evidence depths in 8k-token haystacks ($N=30$). \textbf{Right:} Non-dominated Pareto frontier across 42 $(\alpha, \delta)$ configurations on HotpotQA ($N=150$).}
\label{fig:depth_pareto}
\end{figure*}

Fig.~\ref{fig:depth_pareto} (left) shows reader accuracy across five depths in 8,000-token haystacks. As a notable negative finding relative to earlier LLMs~\cite{lostinthemiddle}, modern RoPE-based \texttt{Qwen2.5-1.5B-Instruct} does not suffer severe middle-context collapse: unfiltered LongRAG fluctuates modestly between 33.3\% (at 25\%/75\% depth) and 40.0\% (at 0\%/50\%), matching E-LongRAG's mean accuracy (36.7\%). Thus, at 8k length on modern readers, E-LongRAG's main benefit is eliminating depth variance (100\% needle hit rate, flat 36.7\% accuracy) and cutting GPU latency from $2,127\text{ ms}$ to $720\text{ ms}$ ($2.95\times$ faster).

Fig.~\ref{fig:depth_pareto} (right) shows the 42-point $(\alpha, \delta)$ Pareto frontier on 150 HotpotQA queries. Moving from conservative ($\alpha=1.25, \delta=0.95$) through balanced ($\alpha=0.25, \delta=0.80$; 71.9\% savings, 74.3\% recall) to aggressive ($\alpha=0.00, \delta=0.70$) raises token savings from 66.1\% to 77.6\% and precision from 58.6\% to 65.9\%, trading 6.3 points of recall (77.0\% to 70.7\%).

\begin{figure*}[!t]
\centering
\includegraphics[width=0.86\textwidth]{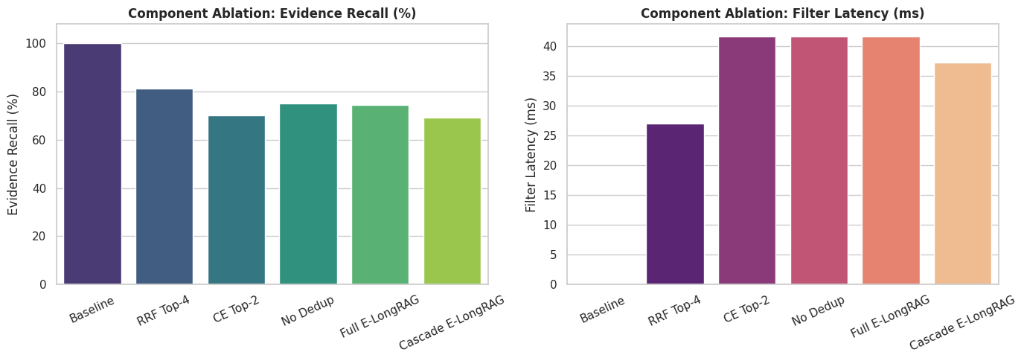}
\caption{Supporting-fact recall (left) and filtering latency (right) across the six HotpotQA ablation configurations ($N=150$).}
\label{fig:ablation}
\end{figure*}

\subsection{Component Ablation, Cascade \& Cost Efficiency}
Table~\ref{tab:ablation} and Fig.~\ref{fig:ablation} isolate each component on 150 HotpotQA queries. Adaptive thresholding recovers 4.3 recall points over static Top-2 at identical latency, and cosine deduplication trims 32.5 redundant tokens for $+0.02\text{ ms}$. Adding 50\% cascade pre-pruning cuts cross-encoder latency by 30\% and reaches 80.8\% token reduction ($248.1$ tokens), but introduces a clear negative trade-off: supporting-fact recall drops another 5.0 points ($74.3\% \rightarrow 69.3\%$) because RRF occasionally discards low-overlap bridge paragraphs before cross-attention sees them.

\begin{table}[!ht]
\centering
\caption{Component ablation on HotpotQA ($N=150$).}
\label{tab:ablation}
\resizebox{\columnwidth}{!}{%
\begin{tabular}{lcccc}
\toprule
\textbf{Method} & \textbf{Tokens} & \textbf{Prec.} & \textbf{Rec.} & \textbf{Lat. (ms)} \\
\midrule
Baseline LongRAG & $1302.0$ & $20.5\%$ & \textbf{$100.0\%$} & \textbf{$0.0$} \\
Hybrid RRF Top-4 & $505.8$ & $41.0\%$ & $81.3\%$ & $27.0$ \\
CE Static Top-2 & \textbf{$214.7$} & \textbf{$70.0\%$} & $70.0\%$ & $41.6$ \\
E-LongRAG (No Dedup) & $421.9$ & $58.1\%$ & $75.0\%$ & $41.6$ \\
Full E-LongRAG & $389.4$ & $59.4\%$ & $74.3\%$ & $41.6$ \\
Cascade (Pre-Prune 50\%) & $248.1$ & $67.7\%$ & $69.3\%$ & $37.2$ \\
\bottomrule
\end{tabular}%
}
\end{table}

At 71.3\% mean token reduction, input API cost per 1,000 queries drops from $\$3.67 \rightarrow \$1.05$ on GPT-4o, $\$4.41 \rightarrow \$1.26$ on Claude 3.5 Sonnet, and $\$0.22 \rightarrow \$0.06$ on Gemini 2.5 Flash. For an 8B FP16 reader ($L=32, H_{\text{KV}}=8, d_h=128$), per-query KV-cache memory ($M_{\text{KV}} = 2 L B T H_{\text{KV}} d_h b$) falls from $183.6\text{ MB}$ to $52.7\text{ MB}$ ($3.5\times$ higher batch concurrency; $31.0\text{ MB}$ under Cascade).

Notably, although filtering reduces supporting-fact recall from 100.0\% to 72.5\% (a second negative trade-off on multi-hop bridge recall), downstream Exact Match stays unchanged (46.0\%) and Token F1 improves by 9.0 points. Many dropped bridge passages are redundant once the primary answer paragraph is isolated, whereas keeping 8--9 distractors causes the 1.5B reader to copy extraneous entities.

\section{Conclusion}
We presented E-LongRAG, a post-retrieval filtering pipeline for long-context RAG. On HotpotQA with \texttt{Qwen2.5-1.5B-Instruct}, E-LongRAG cuts prompt length by 70.3\%, lowers end-to-end latency by $1.83\times$ ($2.95\times$ on 8k haystacks), preserves Exact Match (46.0\%), and improves Answer Token F1 by 9.0 points with zero depth variance. Its optional 50\% cascade pre-pruning cuts tokens by 80.8\% and cross-encoder latency by 30.1\%. Future work includes learning query-dependent $\alpha(q)$ and evaluating larger and multilingual models. Code and notebooks are available at \url{https://github.com/Pranav-Vinodh/Efficient-LongRAG-E-LongRAG}.

\section*{Limitations}
Filtering trades supporting-fact recall (72.5\% vs. 100.0\%) for 70\%--81\% compression; low-scoring multi-hop bridges can be dropped when $\tau_{\min}$ is high. Because \texttt{ms-marco-MiniLM-L-6-v2} has a 512-token window, longer paragraphs must be split before scoring. Finally, we evaluate English HotpotQA with a 1.5B reader; testing 7B--70B readers, multilingual benchmarks, and GPU-batched serving remains future work.

\section*{Ethics Statement}
All experiments use public datasets (HotpotQA, WikiText-2) and open-weight models. E-LongRAG is a stateless filter that stores no user queries, and cutting prompt length by 70\%--81\% lowers inference energy per query.

\clearpage
\bibliography{references}

\end{document}